\documentclass[runningheads]{llncs}
\usepackage[T1]{fontenc}
\usepackage{graphicx}
\usepackage{booktabs}
\usepackage[misc]{ifsym}
\newcommand{\corr}{(\Letter)}
\usepackage{mwe}

\begin{document}

\title{xFract: An Agent‑Driven Approach for Detecting Pathological Fractures in Paediatric Radiology Reports}


\author{Sebin Sabu\inst{1} \corr \and
Ryan Howard \inst{1}  \and
Nuwanthi Yapa Mahathanthila \inst{1}  \and
Kevin Jones \inst{1}  \and
Lucy Turrif \inst{1}  \and
Jonny Sheldon \inst{1}  \and
Alex Eze \inst{1}  \and
Daniel Key \inst{1}  \and
Shiren Patel \inst{1}   \and
Alexander Chesover \inst{1}  \and
Pavithra Rajendran \inst{1} 
}

\tocauthor{Sebin Sabu,Ryan Howard,Nuwanthi Yapa Mahathanthila,Kevin Jones,Lucy Turrif,Jonny Sheldon,Alex Eze,Daniel Key,Shiren Patel,Alexander Chesover,Pavithra Rajendran}

\toctitle{xFract: An Agent-Driven Approach for Detecting Pathological Fractures in Paediatric Radiology Reports}


\authorrunning{Sabu et al.}

\institute{Great Ormond Street Hospital for Children NHS Foundation Trust, London \email{\{sebin.sabu,pavithra.rajendran\}@gosh.nhs.uk}
}

\maketitle              

\begin{abstract}
Continuous monitoring of rare patient-safety events, such as inpatient pathological fractures, is critical for healthcare Quality Improvement (QI) but severely constrained by the reliance on manual auditing of free-text radiology reports. At Great Ormond Street Hospital (GOSH), standard incident reporting historically under-captured true fracture incidence, while severe class imbalance (4\% prevalence) rendered traditional supervised learning approaches ineffective. In this paper, we present \textbf{xFract}, an Agentic AI system deployed and piloted within the hospital setting to autonomously identify inpatient fractures from unstructured paediatric radiology reports. The system includes a clinican-facing user interface application that displays evidences, clinical reasoning and potential fractures identified within reports. Clinicians and the QI team then review and approve these findings. The piloting phase demonstrates that the system reduced monthly clinician validation time from around three days to one hour while maintaining the level of data completeness required for statistical process control. We also provide an interactive demonstration application that showcases the full end‑to‑end pipeline using synthetic paediatric radiology reports within a replica clinician interface. This allows users to explore agent‑driven reasoning chains, NLI‑based safety guardrails, and human‑in‑the‑loop verification, illustrating a highly generalisable approach for unlocking unstructured data in healthcare quality improvement.

\end{abstract}

\section{Introduction}
Pediatric inpatient pathological fractures are rare but clinically significant events, but effective monitoring remains hampered by reliance on a labor-intensive manual review ‐ of unstructured radiology reports. These fractures, typically arising from underlying conditions rather than trauma, account for only ~4\% of cases, making traditional supervised models ineffective due to severe class imbalance. Recent literature highlights that Generative AI and zero/few-shot prompting elegantly bypass the dependency on massive, balanced datasets \cite{kudo2025large,deangeli2022class}. Research has also shown that structured few-shot prompting and Chain-of-Thought (CoT) reasoning can drastically improve an LLM's ability to navigate complex clinical logic, allowing models to extract not just binary classifications but also explanatory rationales directly from the text \cite{reichenpfader2024scoping,leguellec2024performance,aebersold2025implementing}. To address the challenge, we developed and piloted \textbf{xFract}, an Agentic AI system powered by the open‑source medical foundation model MedGemma, designed to autonomously interpret paediatric radiology reports. The system was piloted since September 2024 and evaluation and monitoring has show reduction in the monthly clinician validation workload from several days to under one hour while maintaining the data completeness required for quality improvement monitoring. In this paper, we demonstrate the end-to-end working of the system and provide an interactive web application for assessing the outcomes during clinician review. Through this system, we demonstrate how generative AI can safely unlock unstructured hospital data, enabling scalable and automated patient safety monitoring for rare clinical events.

While existing works have independently explored LLM-based radiology extraction and NLI-based hallucination detection, there is a distinct lack of end-to-end, locally deployable architectures that combine these techniques for continuous clinical Quality Improvement. The \textbf{xFract} system bridges this gap by integrating a primary medical foundation model (\textit{Medgemma-4b-it}) for reasoning with a secondary small language model (\textit{MediPhi-Clinical}) for NLI-based fact verification. This dual-agent approach not only overcomes the class imbalance barrier of rare pathological fractures but also introduces a robust, human-in-the-loop safety net required for operational healthcare deployment.

\section{System Implementation}
\subsection{Secure, end-to-end agentic pipeline with MLOps and structured reasoning}

\begin{figure}[!ht]
\centering
\includegraphics[width=\linewidth]{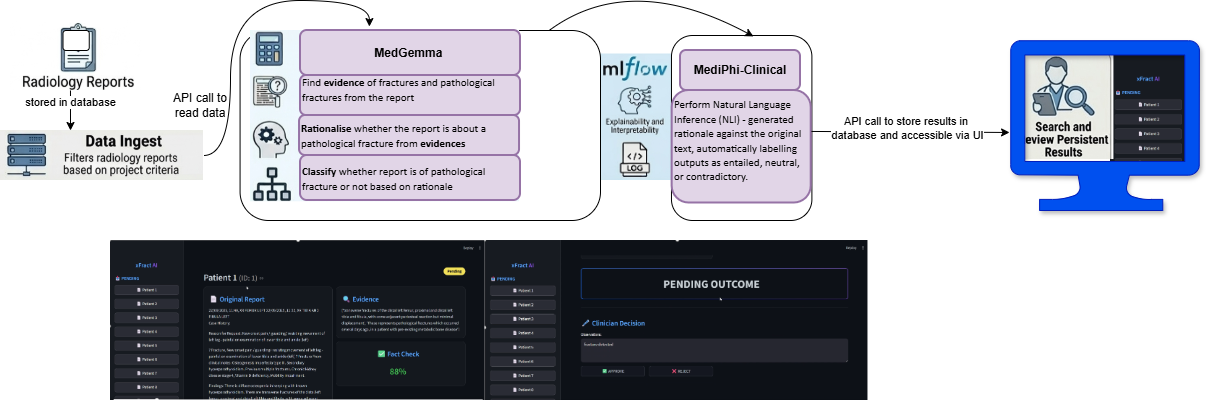}
\caption{End-to-end architecture of the \textbf{xFract} system. Raw paediatric radiology reports are processed by the \textit{Medgemma-4b-it} agent to extract structured evidence, while the \textit{MediPhi-Clinical} NLI layer performs automated fact-checking before surfacing the results in the clinician-facing UI.}
\label{fig:architecture}
\end{figure}

xFract is deployed as a hospital-grade pipeline that ingests monthly Electronic Patient Record (EPR) radiology reports via a secure internal API, applying deterministic exclusion rules to isolate relevant unstructured text. The core inference service runs as a Dockerized agent on on-premise H100 GPU infrastructure. To satisfy the stringent governance requirements of clinical AI, the system’s lifecycle is rigorously managed through an MLOps framework utilizing MLflow. MLflow serves as the central registry to version the foundational model weights, track iterative prompt engineering experiments, and log critical inference telemetry—such as processing latency, schema compliance rates, and the distribution of safety flags. This MLOps integration ensures the complete reproducibility, model provenance, and auditability required for continuous Quality Improvement (QI) monitoring within a healthcare trust.

The generative inference engine is driven by a highly orchestrated prompt architecture designed to enforce deterministic, traceable reasoning. The prompt flow initiates with a system directive establishing the clinical persona, followed by explicitly defined clinical criteria distinguishing pathological from standard traumatic fractures. To effectively handle out-of-distribution rare diseases (e.g., osteogenesis imperfecta), the prompt dynamically injects few-shot, chain-of-thought (CoT) examples. When the medgemma-4b-it model processes the input report, it is strictly constrained to output a standardized JSON schema comprising three elements: a binary classification, a clinically interpretable rationale, and verbatim extracted evidence spans. To mitigate hallucinations, a secondary verification stage invokes a smaller language model (MediPhi-Clinical) to perform Natural Language Inference (NLI). This layer cross-examines the generated rationale against the original text, automatically labeling outputs as entailed, neutral, or contradictory. High-risk cases are subsequently surfaced in a secure, clinician-facing interface that exposes the full reasoning chain, supporting rapid human-in-the-loop validation and reducing monthly auditing time from days to under one hour.

\subsection{Performance Evaluation and Operational Impact}
Evaluated on a severely imbalanced pediatric dataset (~4\% pathological fractures), xFract achieved 91.26\% accuracy, 91.35\% specificity, and a critical 88.89\% recall. In patient safety monitoring, maximizing recall is paramount to avoid missing rare clinical events. While extreme class imbalance naturally suppresses precision (29.09\%) and F1-score (0.4384), xFract purposefully operates as a high-sensitivity, human-in-the-loop triage filter. By efficiently discarding most negative cases while reliably surfacing true fractures for clinician verification, the system drastically streamlines workflows. In deployment at the hospital, this performance profile successfully reduced the monthly manual auditing burden from three days to under one hour.

\subsection{Material}
Code is open-sourced at {GitHub repository} (\url{https://github.com/gosh-dre/xFract}).
The demo video is available here: {Youtube}(\url{https://www.youtube.com/watch?v=yvBkNgoFd-0})

\section{Conclusion}

In conclusion, \textbf{xFract} successfully illustrates the transformative potential of deploying agentic LLM within operational healthcare Quality Improvement workflows. By addressing the severe class imbalance inherent in detecting rare pathological fractures, this system shifts the paradigm from manual, resource-intensive auditing to automated, intelligent surveillance of unstructured paediatric radiology reports. The technical core of our demonstration highlights a robust, on-premise pipeline powered by \textit{Medgemma-4b-it} and rigorously managed through an MLflow MLOps framework. For clinical deployment, the integration of a secondary Natural Language Inference verification layer using \textit{MediPhi-Clinical} provides the necessary safety guardrails to mitigate generative hallucinations and ensure clinician trust. For the ECML PKDD Demo Track, attendees will interact directly with a replica of the clinical user interface to process complex synthetic pediatric reports. This interactive experience will showcase the real-time reasoning of the AI agent, the automated safety flagging mechanism, and the seamless human-in-the-loop validation process that reduced monthly clinical auditing time from days to under one hour at Great Ormond Street Hospital. Ultimately, \textbf{xFract} serves as a practical, highly scalable blueprint for building trustworthy AI systems that unlock the value of unstructured clinical data to tangibly improve patient safety.


%
%
%
%

\end{document}